%% file: 0_main.tex
\documentclass[conference]{IEEEtran}

\usepackage[numbers,sort&compress]{natbib}
\usepackage[bookmarks=true]{hyperref}
\usepackage{amsmath,amssymb}
\usepackage{graphicx}
\usepackage{booktabs}
\usepackage{xcolor}
\usepackage{tikz}
\usetikzlibrary{positioning,arrows.meta,calc}
\usepackage{graphicx}   % \resizebox, which scales the tree to the page width
\usepackage{xcolor}     % all the colors
\usepackage{tikz}
\usetikzlibrary{positioning,arrows.meta,calc}   % arrow tips (Stealth), node placement, coordinate math
\input{figs/tree_caption_macros}                % the caption samples: \capEv, \capR, \capKept, \capTab, ...

\begin{document}
% \title{Social Harness: Continual Learning for Robot Social Intelligence}
\title{Social Harness: Continual Self-Improvement for Robot Social Intelligence}

% \author{Author Names Omitted for Anonymous Review. Paper-ID 3}

\author{
Dong Won Lee$^{1}$,
Hae Won Park$^{1}$,
Chaitanya Ahuja$^{3}$,
Yoon Kim$^{1}$,\\
Paul Pu Liang$^{1}$,
Jon Ferguson$^{1}$,
Louis-Philippe Morency$^{2}$,
Cynthia Breazeal$^{1}$\\[0.5em]
$^{1}$Massachusetts Institute of Technology\\
$^{2}$Carnegie Mellon University \\
$^{3}$Independent Researcher
}
\maketitle

\begin{abstract}
Social robots encounter diverse people, environments, and interaction contexts that cannot be fully anticipated at design time. Consequently, both the failures that emerge and the social capabilities needed to address them are often revealed only through real-world interactions. Yet, most deployed social robotic systems remain static, relying on developers to manually identify failures, diagnose their causes, and implement improvements. We introduce Social Harness, a framework that treats real-world interactions as supervision for continual self-improvement of the robot's harness to improve robot social intelligence. The framework records multimodal interactions, diagnoses behavioral failures, proposes harness improvements and integrates them.  Counterfactual practice via experience replay compares robot behaviors under the original and modified harnesses given identical recorded sensory inputs, using video compositing and a vision-language model judge to assess improvements. A five-day user study with six returning participants (18 sessions) demonstrates end-to-end feasibility: the loop incorporated 40 new modifications, while mean perceived social intelligence ratings rose across three visits. These findings provide promising initial evidence that Social Harness enables continual improvement of robot social intelligence through real-world human--robot interactions.

\end{abstract}

\IEEEpeerreviewmaketitle

\input{z99_main_fig.tex}
\section{Introduction}

\input{1_intro}

\section{Related Work}
\input{2_related}
\input{z98_results_fig}
\section{The Social Harness Framework}
\label{sec:framework}
\input{3_method}

%===========================================================================
 
\section{Study Design}
\label{sec:pilot}
\input{4_pilot}

\section{Results}
\input{6_results}
%===========================================================================

%===========================================================================

\section{Limitations}
\label{sec:discussion}
\input{5_discussion}

\section{Conclusion}
We present Social Harness, a framework for continually improving robot social intelligence through real-world interactions. Our studies demonstrate the feasibility of an autonomous improvement loop on a physical robot, from identifying social failures to proposing and evaluating harness modifications. Increasing participant ratings across days provide initial evidence that real-world interactions can serve as supervision for continual robot social improvement.

%===========================================================================
\clearpage
\bibliographystyle{unsrtnat}
\bibliography{references}

\end{document}

%% file: figs/tree_caption_macros.tex
\definecolor{capGaze}{HTML}{2F6FDB}
\definecolor{capCam}{HTML}{E07B1A}
\definecolor{capStory}{HTML}{D6407A}
\definecolor{capEv}{HTML}{B22222}
\definecolor{capHash}{HTML}{0550AE}
\definecolor{capAdd}{HTML}{1A7F37}
\definecolor{capDel}{HTML}{CF222E}
\definecolor{capGray}{HTML}{8C8C8C}
\DeclareRobustCommand{\capEv}[1]{{\color{capEv}\bfseries\itshape #1}}
\DeclareRobustCommand{\capSpk}[2]{{\setlength{\fboxsep}{0.6pt}\colorbox{#1}{\fontsize{5.5}{6}\selectfont\sffamily\bfseries\upshape\color{white}\,#2\,}}}
\DeclareRobustCommand{\capR}{\capSpk{black!65}{R}}
\DeclareRobustCommand{\capP}{\capSpk{capGaze!85!black}{P}}
\DeclareRobustCommand{\capBox}[3]{\tikz[baseline=(b.base)]\node[draw=capGaze, #1, fill=#2, rounded corners=1.5pt,
  line width=0.5pt, inner xsep=2pt, inner ysep=1pt] (b) {#3};}
\DeclareRobustCommand{\capKept}[1]{\capBox{solid}{capGaze!11}{#1}}
\DeclareRobustCommand{\capSeed}[1]{\capBox{dashed}{white}{#1}}
\DeclareRobustCommand{\capRej}[1]{\capBox{densely dotted}{black!3}{#1}}
\DeclareRobustCommand{\capTab}[1]{\tikz[baseline=(t.base)]\node[draw=black!35, line width=0.3pt, rounded corners=1.2pt,
  fill=white, inner xsep=1.6pt, inner ysep=0.8pt, font=\sffamily\scriptsize, text=black!75] (t) {#1};}
\DeclareRobustCommand{\capHash}[1]{{\ttfamily\color{capHash}#1}}
\DeclareRobustCommand{\capAdd}[1]{{\color{capAdd}#1}}
\DeclareRobustCommand{\capDel}[1]{{\color{capDel}#1}}
\DeclareRobustCommand{\capArrow}[1]{\tikz[baseline=-0.6ex]\draw[-{Stealth[length=1.8mm, width=1.5mm]}, line width=0.8pt,
  draw=#1!85!black] (0,0) -- (0.42,0);}
\DeclareRobustCommand{\capTag}[2]{{\setlength{\fboxsep}{0.8pt}\colorbox{#1!15}{\color{#1!85!black}\strut #2}}}

%% file: z99_main_fig.tex
\begin{figure*}[t]
\centering
\includegraphics[width=\textwidth]{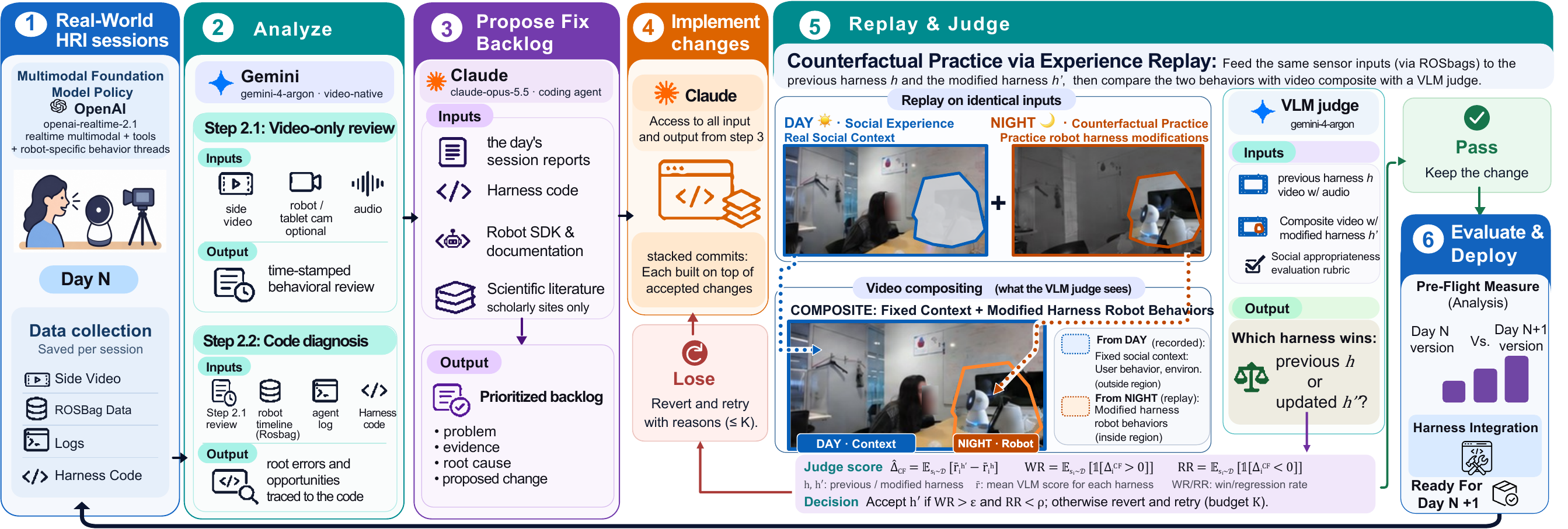}
\caption{The Social Harness loop is composed of (1) recording real interactions, (2) reviewing and diagnosing social behaviors, (3) proposing fixes and (4) implementation, (5) judging and iterative refinement using counterfactual practice via experience replay, and (6) final evaluation before deploying new harness.}
\label{fig:loop}
\vspace{-3mm}
\end{figure*}

%% file: 1_intro.tex
How does a robot learn to be socially intelligent? Human--robot interaction (HRI) research often begins with designers determining what capabilities a social robot needs, then designing systems and/or training  models. However, one cannot anticipate every situation a deployed robot will encounter; shortcomings in social intelligence naturally manifest through open-ended interactions with diverse people across environments and social contexts. If real social interactions reveal where a robot's social intelligence falls short, can these interactions drive its continual improvement after deployment?

Continual improvement of deployed social robots presents three
fundamental challenges: \textbf{(1)} identifying which robot behaviors were socially
appropriate, which fell short, and what could be improved from real-world interactions, where feedback is often implicit, sparse, and unstructured; \textbf{(2)} translating such feedback into targeted system modifications, such as improving the robot's ability to interpret social cues, direct its attention, or coordinate verbal and nonverbal behaviors, where continual learning of model weights through supervised fine-tuning or reinforcement learning pose significant challenges; and \textbf{(3)} determining if a modification constitutes a social improvement in the 
absence of well-defined success criteria under varying social contexts. To this end, we introduce \textbf{Social Harness}, a framework for continually improving robot social intelligence through harness self-improvement from real human--robot interactions.

To address the \textbf{(1) first challenge}, we leverage the 
social reasoning capabilities of modern vision-language 
models (VLMs) \citep{zadeh2019social,mathur2025social,kong2026siv,wachowiak2024large,lee2026shrec} to identify social failures and opportunities 
for improvement from watching multimodal recordings of real-world interactions.  To address the \textbf{(2) second challenge}, we draw on
recent advances in harness self-improvement. By modifying the \emph{harness}---the surrounding
stack that governs how a foundation model perceives, reasons,
uses tools, and acts---agents can acquire and refine
capabilities without requiring updates to model weights
\citep{zhang2026dgm,lee2026metaharness,karten2026continualharness}.
This offers a promising, low-friction path to continual
improvement for deployed social robots. We employ a coding agent to trace observed behavioral failures to their causes within the harness and implement targeted modifications. To address the \textbf{(3) third challenge}, we recognize 
that, unlike many existing applications of harness 
self-improvement, such as coding, 
math, web browsing, games   
\citep{zhang2026dgm,lee2026metaharness,karten2026continualharness,
wei2026evo,hong2026harnessflow} evaluating social improvement is challenging due to the lack of explicitly defined success criteria and its 
context-dependent nature. Rather than prescribing explicit success criteria for social intelligence, we build on the aforementioned social reasoning capabilities of VLMs to assess social improvement  for the original and modified harnesses, using pairwise VLM preferences as a proxy \citep{pmlr-v235-chen24h}. Since social appropriateness is context-dependent, we seek to isolate the effects of harness modifications by comparing robot behaviors within the same fixed social context. Thus, we introduce 
\emph{counterfactual practice via experience replay}, 
in which we execute both harnesses on the physical robot 
using identical sensory inputs recorded during a past
interaction and composite the 
resulting robot behaviors into the original interaction video. By practicing through social experience replay, we can hold the recorded social context fixed to better isolate the effects of harness modifications and counterfactually evaluate them without requiring new human--robot interactions for each proposed modification. Our contributions are:

\begin{enumerate}
    \item \textbf{Social Harness: } a framework for continual improvement of robot social intelligence
    framework that translates feedback from real-world human--robot interactions into targeted harness modifications.
    
    \item \textbf{Counterfactual practice via experience replay}, 
    a method to evaluate robot behaviors from different harnesses with identical recorded social contexts, combining physical robot replay, video compositing, and VLM-based preference judgement.

    \item \textbf{An empirical investigation of continual robot social self-improvement}, a  five-day feasibility study with participant surveys and qualitative feedback.
\end{enumerate}

%% file: 2_related.tex
\noindent \textbf{Continual improvement of social robots in the wild.}
Field deployments show how behaviors designed in the laboratory 
break down in real-world settings 
\citep{sabanovic2006robots,shiomi2006interactive,gockley2005designing}, 
and continual adaptation remains a key challenge for long-term 
interaction \citep{leite2013social}. Prior work has explored 
personalization, affective reinforcement learning, and intrinsically 
motivated social skill acquisition 
\citep{spaulding2022lifelong,gordon2016affective,qureshi2018intrinsically}. 
While these approaches adapt behavior within predefined 
learning architectures, Social Harness discovers social intelligence shortcomings through real interactions and modifies the underlying harness to address them. 

\noindent \textbf{Automated harness engineering and learning.}
Recent work demonstrates that foundation agents can improve their 
capabilities through automated harness learning  
\citep{zhang2026dgm,lee2026metaharness,karten2026continualharness}. 
In robotics and embodied AI, foundation models have similarly been used to generate policies, design reward functions, and acquire reusable skills 
\citep{liang2023code,ma2024eureka,wang2024voyager}. 
These approaches rely on executable tests, simulated 
environments, or verifiable task rewards. Open-ended social 
interactions are difficult to faithfully simulate and lack readily 
verifiable rewards. Social Harness instead derives supervision from real-world interactions and validates modifications through physical robot experience replay. 

\noindent \textbf{Foundation models as judges of social interaction.}
Recent benchmarks investigate foundation models' ability to reason 
about social cues, intentions, and interaction dynamics from 
multimodal observations 
\citep{zadeh2019social,mathur2025social,kong2026siv}. 
In HRI, prior work examines the alignment of foundation model 
judgments with human social intuitions \citep{wachowiak2024large}, 
while SHREC benchmarks their ability to recognize, explain, and 
correct social errors in real-world robot interactions 
\citep{lee2026shrec}. Social Harness builds on these social reasoning 
capabilities, operationalizing them as feedback for 
continual improvement of embodied social intelligence.

%% file: z98_results_fig.tex
\begin{figure*}[t]
\centering
\includegraphics[width=0.90\textwidth]{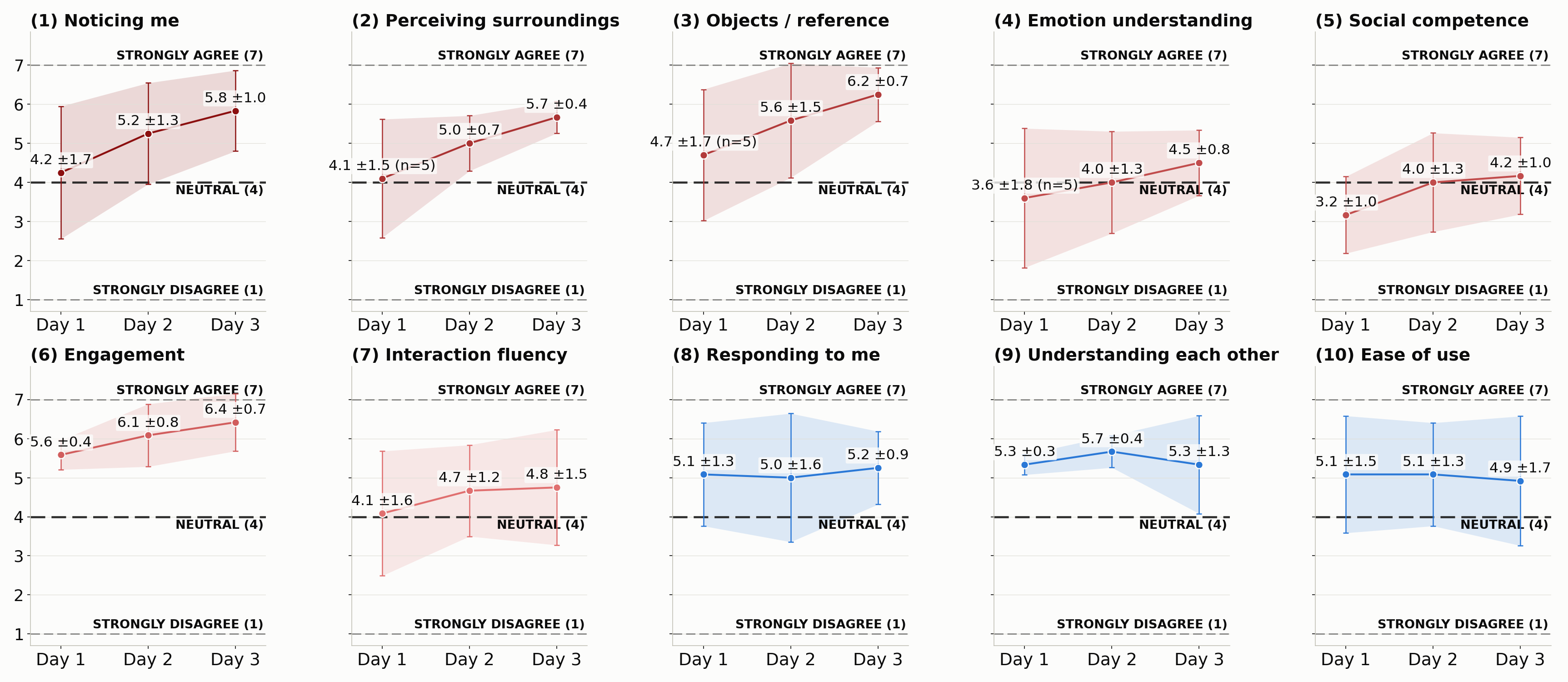}
\caption{Ratings of ten dimensions of perceived social intelligence across three visits by six participants (mean $\pm$ SD, 1--7 scale). The dashed line at 4 denotes the neutral midpoint, separating disagreement from agreement. Several dimensions transition from below to above this threshold across visits, indicating a shift toward positive perceptions of the robot's social intelligence. Red panels indicate improvement, with darker red denoting larger gains; blue panels indicate minimal change.}
\label{fig:dims}
\vspace{-3mm}
\end{figure*}

%% file: 3_method.tex
%===========================================================================
% Section III: The Social Harness framework. Step names follow Fig. 1 (figs/main_fig.pdf).
% Notation: D = {s_i} recorded contexts, pi fixed foundation-model policy, h / h' original / modified
% harness, pi_h policy run through harness h, a_i^h its action, J_phi VLM judge, r_i^h its score.
%===========================================================================

\input{z97_tree_fig}

\textbf{Social Harness} is a loop of six steps (Fig.~\ref{fig:loop}) after (0) initialization. (1) During the day, the robot interacts with
people and records each interaction. (2) Overnight, the loop analyzes the sessions, (3) proposes fixes in the harness, (4) implements them, (5) replays on the physical robot and judges each change, (6) and evaluates and deploys the new version.

\subsection{Step 0: Initializing the Embodied Agent} Social Harness is initialized with two components: (1) a multimodal foundation model of choice that serves as the robot's policy $\pi$, and (2) the robot's stack, such as its ROS-topics, behavior threads, and software development kit, which constitutes the initial harness $h_0$. The harness is everything around $\pi$ that may be modified: its prompt, its tools, and the code that connects it to the robot's sensors and actuators. We write $\pi_h$ for a policy that runs through harness $h$.

\subsection{Step 1: Real-World HRI Sessions with Provenance}
Each session produces a time-synchronized data bundle: a side video with audio of the interaction between the robot and the interlocuter(s) and a ROS2 bag of every command sent to the robot which contains the robot's state and its perception, the agent's logs, and the git commit of the harness that ran. Together, these make each session attributable to a harness version and replayable.

\subsection{Step 2: Diagnosis of Social Intelligence}
In \emph{Step 2.1, video-only review}, a video-native foundation model sees the side-view video and audio that captures the robot and the interlocutor(s) and writes a time-stamped behavioral review, as a careful human observer would. In \emph{Step 2.2,
code-level diagnosis}, it receives that review, a robot timeline from the ROS2 bag, the agent log and the aligned harness code, and traces each observed behavior to a root cause in the code. Separating the two passes allows the model to assess the interaction  based solely on observable behavior from videos, without being biased by knowledge of the implementation, before grounding its diagnosis in the code. 

\subsection{Steps 3 and 4: Propose Fix and Implement}
\label{sec:backlog}
In step 3, a coding agent reads the day's review and diagnoses together with the robot's code repository and documentation, and writes a prioritized \emph{backlog}. Each entry states the problem or opportunity, evidence, root cause, proposed
change, risk, and the salient timestamp. The agent may optionally search scholarly literature, and each cited paper is logged with the specific backlog item. Before implementation, the backlog is sent to
the designer, who can veto any entry. In step 4, the coding agent, without web access, then implements the backlog in an
isolated worktree, one commit per change, each built on the changes already kept to implement $h'$.

\subsection{Step 5: Replay and Judge}
\label{sec:cf}

We evaluate each proposed harness modification with \textbf{counterfactual practice via experience
replay} for each proposed changes in the backlog. At night, the recorded sensory inputs of a day's session are fed again through the modified harness, which runs on the physical robot while the identical side-view camera films it. The robot region of this night video is then composited into the original day
video: the person, the environment and the audio come from the day, and only the robot comes from the
night (Fig.~\ref{fig:loop}, step~5). The resulting video depicts how the modified robot would have behaved in the original interaction context.  A video-native foundational model (VLM) judge compares the original harness and modified harness behaviors within the same interaction context. By holding the social context fixed, we can better isolate the effects of harness modifications without having to reproduce social interactions that cannot be faithfully 
recreated.

\textbf{From experience to practice.}
\emph{Recorded experience:} Let $\mathcal{D} = \{s_i\}_{i=1}^{N}$ 
denote the recorded interaction contexts, where $s_i$ is the 
synchronized multimodal history (audio, video, robot state, 
and prior actions) up to the $i$-th decision point, a moment 
at which the harness issues an action. Given the fixed policy 
$\pi$, let $a_i^{h}$ denote the original robot behavior of harness $h$, and $a_i^{h'}$ the counterfactual behavior of the modified harness $h'$:
\begin{equation}
  a_i^{h} \sim \pi_h(s_i), \qquad
  a_i^{h'} \sim \pi_{h'}(s_i).
  \label{eq:actions}
\end{equation}
\emph{Counterfactual practice:} To obtain $a_i^{h'}$, 
we feed the identical recorded sensory inputs of $s_i$ through the modified harness on the physical robot and record the resulting behavior.

\textbf{Physical replay.} Social appropriateness depends on the spatiotemporal relationships between the robot, its interaction partners, and the environment, which are not fully captured by transcripts or action logs. Physical replay preserves the embodied characteristics of robot behavior (e.g., motor timing, speech latency, and expressive movements). Using \emph{video compositing}, we replace the robot region in the video recorded under the current harness $h$ with that recorded under the modified harness $h'$ during counterfactual practice, preserving human behaviors and the environment to enable evaluation within the same social context.

% VLM judge that assigns a scalar score to the social appropriateness 
% of a robot behavior in its interaction context. To account for the 
% stochastic nature of the foundation model policy $\pi$, we average 
% the scores over $M$ sampled executions per context for both the 
% original harness $h$ and the modified harness $h'$:
% \begin{equation}
%   \bar{r}_i^{h} = \frac{1}{M}\sum_{m=1}^{M}
%   J_\phi\big(s_i, a_{i,m}^{h}\big),
%   \quad
%   \bar{r}_i^{h'} = \frac{1}{M}\sum_{m=1}^{M}
%   J_\phi\big(s_i, a_{i,m}^{h'}\big).
% \end{equation}
% The estimated counterfactual improvement from replacing $h$ with $h'$ 
% in context $s_i$, and its average over the $N$ recorded contexts, are
% \begin{gather}
%   \widehat{\Delta}_{\mathrm{CF}} = \frac{1}{N}
%   \sum_{i=1}^{N} \big( \bar{r}_i^{h'} - \bar{r}_i^{h}\big).
%   \label{eq:avg}
% \end{gather}
% A positive $\widehat{\Delta}_{\mathrm{CF}}$ indicates that the modified 
% harness achieves higher judged social appropriateness on average 
% under identical recorded inputs. Because average improvement can 
% mask regressions in individual contexts, we also report the 
% counterfactual win rate (WR) and regression rate (RR):
% \begin{equation}
%   \mathrm{WR} = \frac{1}{N} \sum_{i=1}^{N}
%   \mathbb{I}\big[\Delta_i^{\mathrm{CF}} > 0\big],
%   \qquad
%   \mathrm{RR} = \frac{1}{N} \sum_{i=1}^{N}
%   \mathbb{I}\big[\Delta_i^{\mathrm{CF}} < 0\big].
%   \label{eq:rates}
% \end{equation}

\textbf{Counterfactual evaluation of improvement.} Let $J_\phi$ be a VLM judge that assigns a 7-point 
Likert-scale rating to the social appropriateness of 
a robot behavior within its interaction context. To account for the 
stochastic nature of the foundation model policy $\pi$, we define 
the expected scores under the original harness $h$ and the 
modified harness $h'$ as
\begin{equation}
  r_i^{h} = 
  \mathbb{E}_{a \sim \pi_h(s_i)}\big[J_\phi(s_i,a)\big],
  \quad
  r_i^{h'} = 
  \mathbb{E}_{a \sim \pi_{h'}(s_i)}\big[J_\phi(s_i,a)\big].
\end{equation}
where we estimate these expectations by averaging the 
scores over $M$ sampled executions per context, denoted by 
$\bar{r}_i^{h}$ and $\bar{r}_i^{h'}$. The estimated counterfactual 
improvement in context $s_i$ and its average over the $N$ 
recorded contexts, $\widehat{\Delta}_{\mathrm{CF}}$, is: 
\begin{equation}
  \Delta_i^{\mathrm{CF}} = \bar{r}_i^{h'} - \bar{r}_i^{h},
  \quad
  \widehat{\Delta}_{\mathrm{CF}} = \frac{1}{N}
  \sum_{i=1}^{N} \Delta_i^{\mathrm{CF}}.
  \label{eq:avg}
\end{equation}
A positive $\widehat{\Delta}_{\mathrm{CF}}$ indicates that the 
modified harness achieves higher judged social appropriateness 
on average under identical input context. Because average 
improvement can mask regressions in individual contexts, we 
also report the counterfactual win rate (WR) and regression 
rate (RR):
\begin{equation}
  \mathrm{WR} = \frac{1}{N}\sum_{i=1}^{N}
  \mathbb{I}\big[\Delta_i^{\mathrm{CF}} > 0\big],
  \quad
  \mathrm{RR} = \frac{1}{N}\sum_{i=1}^{N}
  \mathbb{I}\big[\Delta_i^{\mathrm{CF}} < 0\big].
  \label{eq:rates}
\end{equation}

\textbf{Harness acceptance and iterative refinement.}
Each modification is evaluated against its preceding commit to 
isolate its effect. Given a retry budget $K$ and the current 
retry count $k$, the evaluation outcome is determined by
\begin{equation}
\begin{cases}
  \text{Accept } h', &
  \text{if } \mathrm{WR} > \epsilon
  \land \mathrm{RR} < \rho,\\
  \text{Retry}, & \text{else if } k < K,\\
  \text{Discard } h'\text{ } \& \text{ }\text{Revert } h, & \text{otherwise}.
\end{cases}
\label{eq:accept}
\end{equation}
where $\epsilon$ specifies the required improvement and $\rho$ 
the tolerated regression rate. Iterative refinement occurs if modification fails the acceptance criterion and the currenty retry count $k$ is within the retry budget $K$. Rejected modifications are reverted back, 
while accepted modifications becomes the new baseline.

\subsection{Step 6: Evaluate and Deploy}
The resulting changes from Step 5 form a new harness version $h_{t+1}$. Before deployment, this 
final resulting harness is also evaluated using VLM counterfactual evaluation for analysis. Because every change is its own commit, any subset can be rebuilt and compared. The next morning the robot switches to the newest version automatically.

%% file: z97_tree_fig.tex
\begin{figure*}[t]
\centering
\input{figs/tree.tex}
\vspace{-3mm}
\caption{Harness self-improvement over the five-day study. Columns denote nights; boxes denote proposed
changes grouped by social ability. Each box shows the \capEv{observed issue}
(\capR: robot said, \capP: person said), \textbf{day--change \#}, and harness modification. \capKept{Solid} boxes
indicate retained changes; \capSeed{dashed}, untested; \capRej{dotted with {\color{red!70!black}$\times$}},
rejected after three failed replays. \capTab{Tabs} show \capTab{\capHash{commit ID}\ \capAdd{+added}/\capDel{-deleted}
code lines:\ \textbf{modified harness components}}. Colored arrows (e.g \capArrow{capStory}
and \capTag{capStory}{$\rightarrow$\, day-change \#}) tags indicate dependencies on earlier changes.}
\label{fig:tree}
\vspace{-6mm}
\end{figure*}
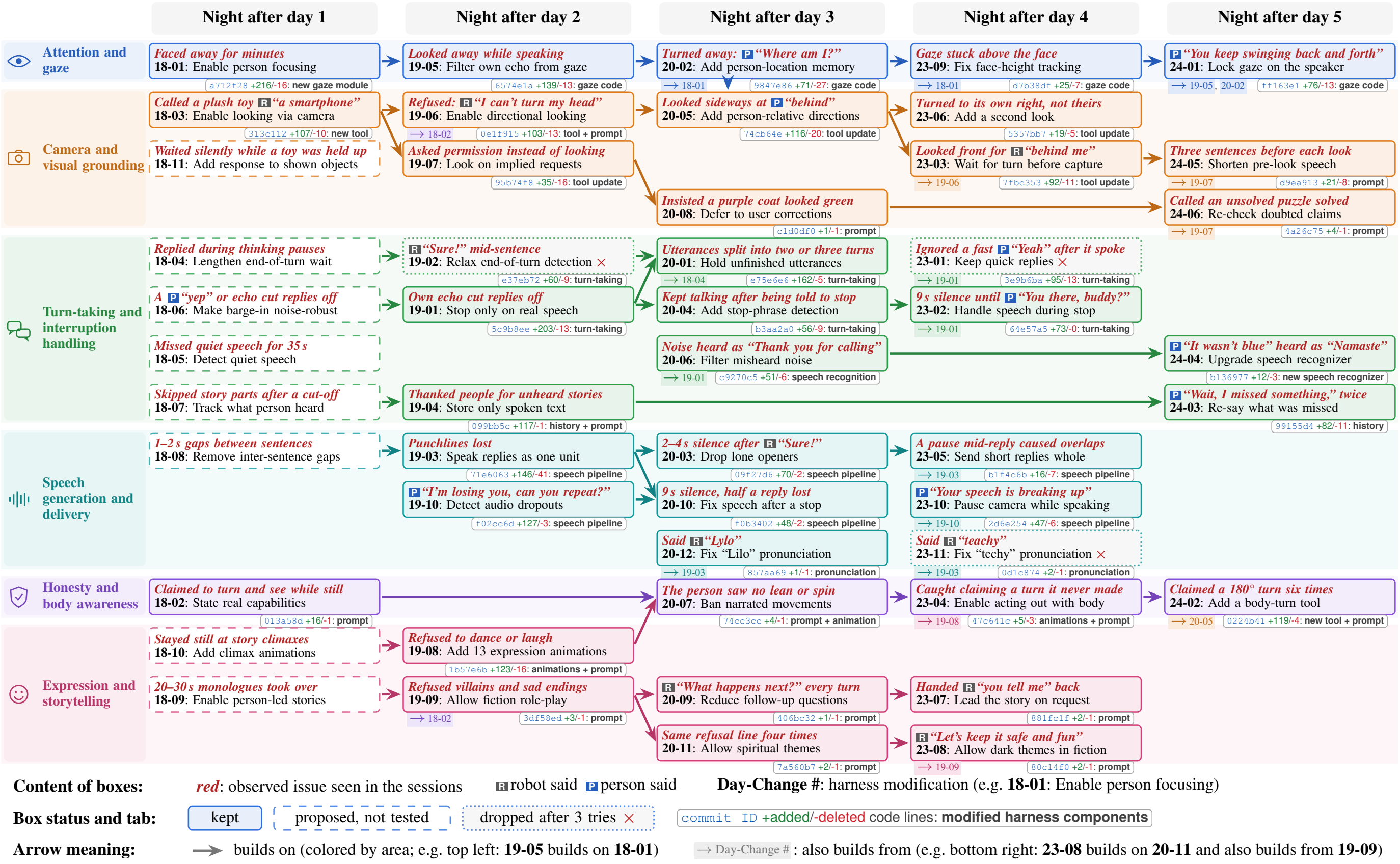

% How the robot changed itself over the five-day study. Each column is one night, and each box is one
% change the loop proposed from that day's sessions, grouped by the social ability it targets. In each box: the change ID (night--number, in bold) and what it does; in red italics, the failure seen in that day's sessions that motivated it, with quotes marked as said by the robot (R) or the person (P); in the bottom tab, the commit, the lines it added and deleted, and the harness component it changed.
% Arrows and ``$\leftarrow$'' tags link a change to the earlier changes it builds on. Solid boxes were kept,
% dashed boxes were proposed but not yet tested, and dotted boxes with $\times$ failed replay three times
% and were dropped.

%% file: figs/tree.tex
% Every change proposed in the five nightly rounds of Study 1, with the evidence behind it and every
% "builds on" link from CHANGES_BY_DAY.md. Evidence is condensed from EVIDENCE_BY_CHANGE.md.
% Arrows: builds-on links drawable without crossing a box. "<- ID" tags: the remaining builds-on links.
% Layout modeled on tree.png: night headings, lane icons, legend.
\begingroup
\definecolor{cGaze}{HTML}{2F6FDB}
\definecolor{cCam}{HTML}{E07B1A}
\definecolor{cBody}{HTML}{8A4FD8}
\definecolor{cTurn}{HTML}{2E9E4A}
\definecolor{cSpeech}{HTML}{159A9C}
\definecolor{cMem}{HTML}{6B7A8F}
\definecolor{cStory}{HTML}{D6407A}
\definecolor{cLog}{HTML}{8C8C8C}
\definecolor{cEv}{HTML}{B22222}% evidence: what the sessions showed
\definecolor{cGray}{HTML}{8C8C8C}% legend arrow samples
\newcommand{\colx}[1]{\fpeval{3.69+#1*3.44}}% 3.44: wider gaps so arrows between columns are visible
\newcommand{\rowy}[1]{\fpeval{-#1*0.66}}
% Speaker badges before quotes: \sR = the robot said it, \sP = the person said it.
\newcommand{\spk}[2]{{\setlength{\fboxsep}{0.45pt}\colorbox{#1}{\fontsize{3.6}{3.8}\selectfont\sffamily\bfseries\upshape\color{white}\,#2\,}}\,}
\newcommand{\sR}{\spk{black!65}{R}}
\newcommand{\sP}{\spk{cGaze!85!black}{P}}
\newcommand{\ev}[1]{{\color{cEv}\bfseries\itshape #1}}
% Second line of a box: the change ID, a colon, and the harness modification.
\newcommand{\fx}[2]{\\[-0.6pt]\textbf{#1}:\ #2}
% "<- ID" tags: each source ID in the colour of its area (text as the arrows, background as the boxes).
\newcommand{\srctag}[2]{{\setlength{\fboxsep}{0.6pt}\colorbox{#1!15}{\color{#1!85!black}\strut #2}}}
\newcommand{\also}[1]{\hfill{\color{black!50}\fontsize{4.3}{5}\selectfont$\rightarrow$\,#1}}
% Commit and size of each change, shown first in its bottom tab ("0224b41 +119/-4: new tool + prompt").
% figs/tree_sizes.tex holds \setchange{ID}{hash}{added}{deleted} lines, generated by
% tools/change_sizes.py from the harness repository. IDs without an entry show only the component.
\definecolor{cHash}{HTML}{0550AE}
\definecolor{cAdd}{HTML}{1A7F37}
\definecolor{cDel}{HTML}{CF222E}
\makeatletter
\providecommand{\setchange}[4]{\expandafter\def\csname chg@#1\endcsname{%
  {\ttfamily\color{cHash}#2}\ {\color{cAdd}+#3}/{\color{cDel}-#4}:\ }}
\providecommand{\chprefix}[1]{\ifcsname chg@#1\endcsname\csname chg@#1\endcsname\fi}
\makeatother
% Commit, lines added and lines deleted per change (from tools/change_sizes.py, harness repository).
\setchange{18-01}{a712f28}{216}{16}
\setchange{19-05}{6574e1a}{139}{13}
\setchange{20-02}{9847e86}{71}{27}
\setchange{23-09}{d7b38df}{25}{7}
\setchange{24-01}{ff163e1}{76}{13}
\setchange{18-03}{313c112}{107}{10}
\setchange{19-06}{0e1f915}{103}{13}
\setchange{19-07}{95b74f8}{35}{16}
\setchange{20-05}{74cb64e}{116}{20}
\setchange{20-08}{c1d0df0}{1}{1}
\setchange{23-06}{5357bb7}{19}{5}
\setchange{23-03}{7fbc353}{92}{11}
\setchange{24-05}{d9ea913}{21}{8}
\setchange{24-06}{4a26c75}{4}{1}
\setchange{19-02}{e37eb72}{60}{9}
\setchange{19-01}{5c9b8ee}{203}{13}
\setchange{19-04}{099bb5c}{117}{1}
\setchange{20-01}{e75e6e6}{162}{5}
\setchange{20-04}{b3aa2a0}{56}{9}
\setchange{20-06}{c9270c5}{51}{6}
\setchange{23-01}{3e9b6ba}{95}{13}
\setchange{23-02}{64e57a5}{73}{0}
\setchange{24-04}{b136977}{12}{3}
\setchange{24-03}{99155d4}{82}{11}
\setchange{19-03}{71e6063}{146}{41}
\setchange{19-10}{f02cc6d}{127}{3}
\setchange{20-03}{09f27d6}{70}{2}
\setchange{20-10}{f0b3402}{48}{2}
\setchange{20-12}{857aa69}{1}{1}
\setchange{23-05}{b1f4c6b}{16}{7}
\setchange{23-10}{2d6e254}{47}{6}
\setchange{23-11}{0d1c874}{2}{1}
\setchange{18-02}{013a58d}{16}{1}
\setchange{20-07}{74cc3cc}{4}{1}
\setchange{23-04}{47c641c}{5}{3}
\setchange{24-02}{0224b41}{119}{4}
\setchange{19-08}{1b57e6b}{123}{16}
\setchange{19-09}{3df58ed}{3}{1}
\setchange{20-09}{406bc32}{1}{1}
\setchange{20-11}{7a560b7}{2}{1}
\setchange{23-07}{881fc1f}{2}{1}
\setchange{23-08}{80c14f0}{2}{1}
\newcommand{\nd}[9]{\node[kept=#4, alsotag={#8}, kindtag={\chprefix{#5}\textbf{#9}}] (#1) at (\colx{#2},\rowy{#3}) {\ev{#7}\fx{#5}{#6}};}
\newcommand{\sd}[9]{\node[seed=#4] (#1) at (\colx{#2},\rowy{#3}) {\ev{#7}\fx{#5}{#6}};}
\newcommand{\rj}[9]{\node[rej=#4, alsotag={#8}, kindtag={\chprefix{#5}\textbf{#9}}] (#1) at (\colx{#2},\rowy{#3}) {\ev{#7}\fx{#5}{#6\,{\color{red!70!black}$\times$}}};}
% ---- small icons, drawn at (#1) in color #2 ----
\newcommand{\icEye}[2]{\begin{scope}[shift={(#1)},line width=0.5pt,draw=#2]
  \draw (-0.15,0) .. controls (-0.05,0.1) and (0.05,0.1) .. (0.15,0) .. controls (0.05,-0.1) and (-0.05,-0.1) .. (-0.15,0);
  \fill[#2] (0,0) circle (0.04);\end{scope}}
\newcommand{\icCam}[2]{\begin{scope}[shift={(#1)},line width=0.5pt,draw=#2]
  \draw[rounded corners=0.5pt] (-0.14,-0.08) rectangle (0.14,0.08); \draw (0,0) circle (0.045);
  \draw (-0.05,0.08) -- (-0.03,0.11) -- (0.03,0.11) -- (0.05,0.08);\end{scope}}
\newcommand{\icFace}[2]{\begin{scope}[shift={(#1)},line width=0.5pt,draw=#2]
  \draw (0,0) circle (0.12); \fill[#2] (-0.04,0.03) circle (0.015) (0.04,0.03) circle (0.015);
  \draw (-0.06,-0.03) arc (200:340:0.064);\end{scope}}
\newcommand{\icTalk}[2]{\begin{scope}[shift={(#1)},line width=0.5pt,draw=#2]
  \draw[rounded corners=1pt] (-0.15,-0.02) rectangle (0.03,0.1); \draw (-0.11,-0.02) -- (-0.12,-0.06) -- (-0.07,-0.02);
  \draw[rounded corners=1pt] (-0.03,-0.11) rectangle (0.15,0.0); \draw (0.11,-0.11) -- (0.12,-0.15) -- (0.07,-0.11);\end{scope}}
\newcommand{\icWave}[2]{\begin{scope}[shift={(#1)},line width=0.6pt,draw=#2]
  \foreach \x/\h in {-0.12/0.03,-0.07/0.07,-0.02/0.11,0.03/0.06,0.08/0.09,0.13/0.04} \draw (\x,-\h) -- (\x,\h);\end{scope}}
\newcommand{\icDoc}[2]{\begin{scope}[shift={(#1)},line width=0.5pt,draw=#2]
  \draw (-0.09,-0.12) rectangle (0.09,0.12); \foreach \y in {0.06,0,-0.06} \draw (-0.05,\y) -- (0.05,\y);\end{scope}}
\newcommand{\icBook}[2]{\begin{scope}[shift={(#1)},line width=0.5pt,draw=#2]
  \draw (0,-0.08) -- (-0.15,-0.05) -- (-0.15,0.09) -- (0,0.06) -- (0.15,0.09) -- (0.15,-0.05) -- cycle; \draw (0,-0.08) -- (0,0.06);\end{scope}}
\newcommand{\icShield}[2]{\begin{scope}[shift={(#1)},line width=0.5pt,draw=#2]
  \draw (0,0.13) -- (0.11,0.09) -- (0.1,-0.04) .. controls (0.08,-0.1) and (0.03,-0.12) .. (0,-0.14) .. controls (-0.03,-0.12) and (-0.08,-0.1) .. (-0.1,-0.04) -- (-0.11,0.09) -- cycle;
  \draw (-0.045,0) -- (-0.01,-0.04) -- (0.05,0.04);\end{scope}}
\newcommand{\icList}[2]{\begin{scope}[shift={(#1)},line width=0.5pt,draw=#2]
  \foreach \y in {0.07,0,-0.07} {\fill[#2] (-0.11,\y) circle (0.015); \draw (-0.07,\y) -- (0.12,\y);}\end{scope}}
\resizebox{\textwidth}{!}{%
\begin{tikzpicture}[
  base/.style={rounded corners=1.5pt, minimum height=0.48cm, text width=2.98cm, inner xsep=2pt,
               inner ysep=0.5pt, align=left, font=\fontsize{5.0}{5.7}\selectfont},
  kept/.style={base, draw=#1, fill=#1!11, line width=0.5pt},
  seed/.style={base, draw=#1!80, dashed, fill=white, line width=0.5pt},
  rej/.style={base, draw=#1!80, densely dotted, fill=black!3, line width=0.6pt},
  e/.style={-{Stealth[length=2.0mm, width=1.6mm]}, line width=0.9pt, draw=#1!85!black, shorten >=0.6pt, shorten <=0.6pt},
  es/.style={e=#1, dashed},
  kindtag/.code={\if\relax\detokenize{#1}\relax\else\pgfkeysalso{label={[anchor=north east, xshift=-3pt, yshift=0.2pt,
    inner xsep=1.4pt, inner ysep=0.7pt, fill=white, draw=black!35, line width=0.3pt, rounded corners=1.2pt,
    font=\fontsize{3.55}{3.9}\selectfont\sffamily, text=black!75]south east:#1}}\fi},
  alsotag/.code={\if\relax\detokenize{#1}\relax\else\pgfkeysalso{label={[anchor=north west, xshift=1.5pt, yshift=0.2pt,
    inner sep=0pt, font=\fontsize{3.9}{4.2}\selectfont,
    text=black!55]south west:#1}}\fi},
  lanelab/.style={font=\fontsize{5.4}{6.1}\selectfont\bfseries, align=left, text width=1.40cm, anchor=west, execute at begin node=\hyphenpenalty10000\relax},
]
% ---------- column headings ----------
\foreach \c in {0,...,4} {
  \fill[black!4, rounded corners=2pt] ({\colx{\c}-1.53},0.36) rectangle ({\colx{\c}+1.53},0.80);
  \pgfmathtruncatemacro{\d}{\c+1}
  \node[font=\fontsize{6.6}{7.4}\selectfont\bfseries] at (\colx{\c},0.58) {Night after day \d};
}
% ---------- lanes ----------
\foreach \top/\bot/\name/\col/\ic in {0/0/{Attention and gaze}/cGaze/\icEye,
    1/3/{Camera and visual grounding}/cCam/\icCam,
    4/7/{\mbox{Turn-taking} and interruption handling}/cTurn/\icTalk,
    8/10/{Speech generation and delivery}/cSpeech/\icWave,
    11/11/{Honesty and body awareness}/cBody/\icShield,
    12/14/{Expression and storytelling}/cStory/\icFace} {
  \fill[\col!5] (0.12,{\rowy{\top}+0.28}) rectangle (\colx{4}+1.6,{\rowy{\bot}-0.28});
  \fill[\col!10, rounded corners=2pt] (0.16,{\rowy{\top}+0.25}) rectangle (2.08,{\rowy{\bot}-0.25});
  \ic{0.36,{(\rowy{\top}+\rowy{\bot})/2}}{\col!85!black}
  \node[lanelab, text=\col!85!black] at (0.56,{(\rowy{\top}+\rowy{\bot})/2}) {\name};
}
% ---------- nodes ----------
% attention and gaze
\nd{g1}{0}{0}{cGaze}{18-01}{Enable person focusing}{Faced away for minutes}{}{new gaze module}
\nd{g2}{1}{0}{cGaze}{19-05}{Filter own echo from gaze}{Looked away while speaking}{}{gaze code}
\nd{g3}{2}{0}{cGaze}{20-02}{Add person-location memory}{Turned away: \sP``Where am I?''}{\srctag{cGaze}{$\rightarrow$\,18-01}}{gaze code}
\nd{g4}{3}{0}{cGaze}{23-09}{Fix face-height tracking}{Gaze stuck above the face}{\srctag{cGaze}{$\rightarrow$\,18-01}}{gaze code}
\nd{g5}{4}{0}{cGaze}{24-01}{Lock gaze on the speaker}{\sP``You keep swinging back and forth''}{\srctag{cGaze}{$\rightarrow$\,19-05}, \srctag{cGaze}{20-02}}{gaze code}
% camera and visual grounding
\nd{c1}{0}{1}{cCam}{18-03}{Enable looking via camera}{Called a plush toy \sR``a smartphone''}{}{new tool}
\sd{c0}{0}{2}{cCam}{18-11}{Add response to shown objects}{Waited silently while a toy was held up}{}{}
\nd{c2}{1}{1}{cCam}{19-06}{Enable directional looking}{Refused: \sR``I can't turn my head''}{\srctag{cBody}{$\rightarrow$\,18-02}}{tool + prompt}
\nd{c3}{1}{2}{cCam}{19-07}{Look on implied requests}{Asked permission instead of looking}{}{tool update}
\nd{c4}{2}{1}{cCam}{20-05}{Add person-relative directions}{Looked sideways at \sP``behind''}{}{tool update}
\nd{c5}{2}{3}{cCam}{20-08}{Defer to user corrections}{Insisted a purple coat looked green}{}{prompt}
\nd{c6}{3}{1}{cCam}{23-06}{Add a second look}{Turned to its own right, not theirs}{}{tool update}
\nd{c7}{3}{2}{cCam}{23-03}{Wait for turn before capture}{Looked front for \sR``behind me''}{\srctag{cCam}{$\rightarrow$\,19-06}}{tool update}
\nd{c8}{4}{2}{cCam}{24-05}{Shorten pre-look speech}{Three sentences before each look}{\srctag{cCam}{$\rightarrow$\,19-07}}{prompt}
\nd{c9}{4}{3}{cCam}{24-06}{Re-check doubted claims}{Called an unsolved puzzle solved}{\srctag{cCam}{$\rightarrow$\,19-07}}{prompt}
% turn-taking and interruption handling
\sd{t0}{0}{4}{cTurn}{18-04}{Lengthen end-of-turn wait}{Replied during thinking pauses}{}{}
\sd{t9}{0}{5}{cTurn}{18-06}{Make barge-in noise-robust}{A \sP``yep'' or echo cut replies off}{}{}
\sd{t8}{0}{6}{cTurn}{18-05}{Detect quiet speech}{Missed quiet speech for 35\,s}{}{}
\sd{m0}{0}{7}{cTurn}{18-07}{Track what person heard}{Skipped story parts after a cut-off}{}{}
\rj{t1}{1}{4}{cTurn}{19-02}{Relax end-of-turn detection}{\sR``Sure!'' mid-sentence}{}{turn-taking}
\nd{t2}{1}{5}{cTurn}{19-01}{Stop only on real speech}{Own echo cut replies off}{}{turn-taking}
\nd{m1}{1}{7}{cTurn}{19-04}{Store only spoken text}{Thanked people for unheard stories}{}{history + prompt}
\nd{t3}{2}{4}{cTurn}{20-01}{Hold unfinished utterances}{Utterances split into two or three turns}{\srctag{cTurn}{$\rightarrow$\,18-04}}{turn-taking}
\nd{t4}{2}{5}{cTurn}{20-04}{Add stop-phrase detection}{Kept talking after being told to stop}{}{turn-taking}
\nd{t5}{2}{6}{cTurn}{20-06}{Filter misheard noise}{Noise heard as ``Thank you for calling''}{\srctag{cTurn}{$\rightarrow$\,19-01}}{speech recognition}
\rj{t7}{3}{4}{cTurn}{23-01}{Keep quick replies}{Ignored a fast \sP``Yeah'' after it spoke}{\srctag{cTurn}{$\rightarrow$\,19-01}}{turn-taking}
\nd{t6}{3}{5}{cTurn}{23-02}{Handle speech during stop}{9\,s silence until \sP``You there, buddy?''}{\srctag{cTurn}{$\rightarrow$\,19-01}}{turn-taking}
\nd{t10}{4}{6}{cTurn}{24-04}{Upgrade speech recognizer}{\sP``It wasn't blue'' heard as ``Namaste''}{}{new speech recognizer}
\nd{m2}{4}{7}{cTurn}{24-03}{Re-say what was missed}{\sP``Wait, I missed something,'' twice}{}{history}
% speech generation and delivery
\sd{s0}{0}{8}{cSpeech}{18-08}{Remove inter-sentence gaps}{1--2\,s gaps between sentences}{}{}
\nd{s1}{1}{8}{cSpeech}{19-03}{Speak replies as one unit}{Punchlines lost}{}{speech pipeline}
\nd{s2}{1}{9}{cSpeech}{19-10}{Detect audio dropouts}{\sP``I'm losing you, can you repeat?''}{}{speech pipeline}
\nd{s3}{2}{8}{cSpeech}{20-03}{Drop lone openers}{2--4\,s silence after \sR``Sure!''}{}{speech pipeline}
\nd{s4}{2}{9}{cSpeech}{20-10}{Fix speech after a stop}{9\,s silence, half a reply lost}{}{speech pipeline}
\nd{s5}{2}{10}{cSpeech}{20-12}{Fix ``Lilo'' pronunciation}{Said \sR``Lylo''}{\srctag{cSpeech}{$\rightarrow$\,19-03}}{pronunciation}
\nd{s6}{3}{8}{cSpeech}{23-05}{Send short replies whole}{A pause mid-reply caused overlaps}{\srctag{cSpeech}{$\rightarrow$\,19-03}}{speech pipeline}
\nd{s7}{3}{9}{cSpeech}{23-10}{Pause camera while speaking}{\sP``Your speech is breaking up''}{\srctag{cSpeech}{$\rightarrow$\,19-10}}{speech pipeline}
\rj{s8}{3}{10}{cSpeech}{23-11}{Fix ``techy'' pronunciation}{Said \sR``teachy''}{\srctag{cSpeech}{$\rightarrow$\,19-03}}{pronunciation}
% honesty and body awareness
\nd{b1}{0}{11}{cBody}{18-02}{State real capabilities}{Claimed to turn and see while still}{}{prompt}
\nd{b3}{2}{11}{cBody}{20-07}{Ban narrated movements}{The person saw no lean or spin}{}{prompt + animation}
\nd{b4}{3}{11}{cBody}{23-04}{Enable acting out with body}{Caught claiming a turn it never made}{\srctag{cStory}{$\rightarrow$\,19-08}}{animations + prompt}
\nd{b5}{4}{11}{cBody}{24-02}{Add a body-turn tool}{Claimed a 180\textdegree{} turn six times}{\srctag{cCam}{$\rightarrow$\,20-05}}{new tool + prompt}
% expression and storytelling
\sd{b0}{0}{12}{cStory}{18-10}{Add climax animations}{Stayed still at story climaxes}{}{}
\nd{b2}{1}{12}{cStory}{19-08}{Add 13 expression animations}{Refused to dance or laugh}{}{animations + prompt}
\sd{r0}{0}{13}{cStory}{18-09}{Enable person-led stories}{20--30\,s monologues took over}{}{}
\nd{r1}{1}{13}{cStory}{19-09}{Allow fiction role-play}{Refused villains and sad endings}{\srctag{cBody}{$\rightarrow$\,18-02}}{prompt}
\nd{r2}{2}{13}{cStory}{20-09}{Reduce follow-up questions}{\sR``What happens next?'' every turn}{}{prompt}
\nd{r3}{2}{14}{cStory}{20-11}{Allow spiritual themes}{Same refusal line four times}{}{prompt}
\nd{r4}{3}{13}{cStory}{23-07}{Lead the story on request}{Handed \sR``you tell me'' back}{}{prompt}
\nd{r5}{3}{14}{cStory}{23-08}{Allow dark themes in fiction}{\sR``Let's keep it safe and fun''}{\srctag{cStory}{$\rightarrow$\,19-09}}{prompt}
% ---------- edges ----------
% Arrows only join boxes in the same or the next row; links that would skip a row (19-01 -> 20-06,
% 19-03 -> 20-12) are "<- ID" tags under the later box instead.
\foreach \a/\b in {g1/g2, g2/g3, g3/g4, g4/g5} \draw[e=cGaze] (\a) -- (\b);
\draw[e=cGaze] ([xshift=-0.6cm]g3.south) -- ([xshift=-0.6cm]c4.north);
\foreach \a/\b in {c1/c2, c1/c3, c2/c4, c4/c6, c4/c7, c7/c8, c3/c5, c5/c9} \draw[e=cCam] (\a.east) -- (\b.west);
\draw[es=cTurn] (t0) -- (t1);
\draw[es=cTurn] (t9) -- (t2);
\draw[es=cTurn] (t1) -- (t3);
\draw[es=cTurn] (m0) -- (m1);
\foreach \a/\b in {t2/t3, t2/t4, t4/t6, t5/t10, m1/m2} \draw[e=cTurn] (\a.east) -- (\b.west);
\draw[es=cSpeech] (s0) -- (s1);
\foreach \a/\b in {s1/s3, s1/s4, s2/s4, s3/s6} \draw[e=cSpeech] (\a.east) -- (\b.west);
\foreach \a/\b in {b1/b3, b3/b4, b4/b5} \draw[e=cBody] (\a.east) -- (\b.west);
\draw[e=cStory] (b2.east) -- (b3.west);
\draw[es=cStory] (b0) -- (b2);
\draw[es=cStory] (r0) -- (r1);
\foreach \a/\b in {r1/r2, r1/r3, r2/r4, r3/r5} \draw[e=cStory] (\a.east) -- (\b.west);
% ---------- legend ----------
% Three compact rows, each with a heading and read left to right: content of boxes; box status and tab;
% arrow meaning, with examples.
\begin{scope}[shift={(0,{\rowy{14}-0.58})}, font=\fontsize{6.5}{7.2}\selectfont]
  % Row headings, in the left column under the area labels.
  \node[anchor=west, font=\fontsize{6.7}{7.4}\selectfont\bfseries] at (0.16,0) {Content of boxes:};
  \node[anchor=west, font=\fontsize{6.7}{7.4}\selectfont\bfseries] at (0.16,-0.44) {Box status and tab:};
  \node[anchor=west, font=\fontsize{6.7}{7.4}\selectfont\bfseries] at (0.16,-0.88) {Arrow meaning:};
  % row 1: the issue (with quote badges), then the change
  \node[anchor=west] (L1) at (2.65,0) {{\color{cEv}\bfseries\itshape red}: observed issue seen in the sessions};
  \node[anchor=west] (L2) at ([xshift=0.2cm]L1.east) {\sR robot said \ \sP person said};
  \node[anchor=west] (L3) at ([xshift=0.3cm]L2.east) {\textbf{Day-Change \#}: harness modification (e.g.\ \textbf{18-01}: Enable person focusing)};
  % row 2: box styles, the bottom tab
  \node[kept=cGaze, text width=0.85cm, minimum height=0.32cm, align=center, font=\fontsize{6.3}{7}\selectfont, anchor=west] (M1) at (2.65,-0.44) {kept};
  \node[seed=cGaze, text width=2.25cm, minimum height=0.32cm, align=center, font=\fontsize{6.3}{7}\selectfont, anchor=west] (M2) at ([xshift=0.15cm]M1.east) {proposed, not tested};
  \node[rej=cGaze, text width=2.45cm, minimum height=0.32cm, align=center, font=\fontsize{6.3}{7}\selectfont, anchor=west] (M3) at ([xshift=0.15cm]M2.east) {dropped after 3 tries {\color{red!70!black}$\times$}};
  \node[draw=black!35, line width=0.3pt, rounded corners=1.2pt, fill=white, inner xsep=1.4pt, inner ysep=0.7pt,
    font=\fontsize{5.5}{6}\selectfont\sffamily, text=black!75, anchor=west] (M4) at ([xshift=0.3cm]M3.east)
    {{\ttfamily\color{cHash}commit ID}\ {\color{cAdd}+added}/{\color{cDel}-deleted} code lines:\ \textbf{modified harness components}};
  % row 3: arrows, drawn like those in the figure, with examples
  \draw[e=cGray] (2.7,-0.88) -- ++(0.45,0) coordinate (A1);
  \node[anchor=west] (A2) at (A1) {builds on (colored by area; e.g.\ top left: \textbf{19-05} builds on \textbf{18-01})};
  \node[anchor=west, inner sep=0pt, font=\fontsize{4.9}{5.3}\selectfont] (A3) at ([xshift=0.35cm]A2.east)
    {\srctag{cGray}{$\rightarrow$\,Day-Change \#}};
  \node[anchor=west, inner xsep=0.5pt] at (A3.east) {: also builds from (e.g.\ bottom right: \textbf{23-08} builds on \textbf{20-11} and also builds from \textbf{19-09})};
\end{scope}
\end{tikzpicture}}
\endgroup

%% file: 4_pilot.tex
%===========================================================================
% Section IV: Pilot study (Study 1). Grounds the hypotheses of Sec. V.
% Participant IDs: P1=pid0004, P2=pid0005, P3=pid0006, P4=pid0007, P5=pid0008, P6=pid0009.
% Numbers: ~/SRIRACHA/voice_agent/logs/survey_analysis_5days/ (overall.csv, dimension_scores.csv,
% gemini_coverage.json, retries.csv, CHANGES_BY_DAY.md).
% Earlier versions are in _backup_2026-11-29_detailed/.
%===========================================================================

We implement Social Harness on the \texttt{Jibo} robot \cite{park2024jibo}, a tabletop social robot with an expressive three-axis body, a screen face, microphones and cameras. The policy $\pi$ is a realtime multimodal model with tool calls \texttt{openai-realtime-2.1}, the video-native foundation model
that analyzes sessions and judges replays is \texttt{gemini-4-argon} and the coding agent is  \texttt{claude-opus-5.5}. This heterogeneous configuration illustrates the plug-and-play nature of Social Harness, allowing foundation models from different providers to be independently integrated and replaced according to their respective capabilities. 

\subsection{Protocol}
We deployed the full loop for one week with with six adults who were recruited  from the authors' department via email (N=6, 3F, 3M, $M=28.5$, $SD=10.8$). Over five study days within one week, each participant interacted with Jibo three times, one to four days apart, yielding 18 sessions ($M=12.0$ min, range: 5.3--18.4 min). For the first five minutes, participants co-created a story with the robot around three provided objects, which changed  each day. For the remaining time, participants interacted freely and were encouraged to challenge the robot's social intelligence. The improvement loop ran after each study day, so  participants encountered a newer harness at each visit. The study was approved by the institutional review board, and informed consent was obtained from all participants. After each session, participants rated 20 questions spanning ten social dimensions on a 
1--7 scale. Dimensions were adapted from the Networked Minds scale \citep{harms2004internal, leite2009time} (social presence, noticing me, engagement, understanding each other, emotion understanding, and responding to me), System Usability Scale \citep{brooke1996sus} (ease of use), RAPS scale \citep{silva2024raps} (perceiving surroundings), CCR scale \citep{lin2025ccr} (interaction fluency) and Perceived Social Intelligence scale \citep{barchard2020measuring} (objects and reference, and social competence. Participants also provided 
open-ended spoken feedback in response to 
the prompt: ``Were there any moments when the robot behaved particularly well or poorly?''

%% file: 6_results.tex
\subsection{Interaction Survey Results}
\label{sec:pilot-ratings}
The mean overall rating rose from $4.62$ to $5.05$ and $5.33$ 
over the three visits (Fig.~\ref{fig:dims}). Notably, several
dimensions crossed the neutral midpoint ($4$), reflecting a shift
from disagreement to agreement regarding the robot's
social capabilities. Noticing me ($+1.58$), perceiving surroundings
($+1.25$), and objects and reference ($+1.17$) showed the largest
gains, consistent with the capabilities targeted by the gaze and
camera harness modifications. P3, whose robot had repeatedly misidentified plush toys as 
``a phone or a rectangular object'' despite lacking visual capabilities, said at the next visit:
``Compared to last time, I think Jibo behaved a lot better.
He was able to properly look at me and identify all the objects''
(rating $3.10 \rightarrow 4.05 \rightarrow 5.55$).

\subsection{Changes to the Harness}
\label{sec:pilot-changes}
Over 5 nights, the loop proposed 53 changes and kept 40 (Fig.~\ref{fig:tree}). Of 44 changes judged by counterfactual practice via experience replay, only 29 (66\%) were accepted on the first attempt. Retrying a failed change recovered 10 on the second attempt and 1 on the third, raising acceptance to 40 (91\%). Beyond rewriting the prompt, the loop adjusted the speech pipeline around the foundation model, built new
tools such as a camera tool (18-03) and a body-turn tool (24-02), exposed 13 animations from the robot's SDK
as expressions (19-08), and used its built-in face detection to orient the head to the person (18-01). New
abilities were scaffolded on earlier ones. The camera tool (18-03) gained a directional look (19-06), then
directions relative to the person (20-05), then a second look when the object was out of view (23-06).

% \subsection{Acceptances and Retries}
% \label{sec:pilot-judge}

\subsection{Effectiveness of the VLM Observer}
\label{sec:pilot-observer}
To assess VLM as an observer of social interaction, we use participants' spoken feedback as a reference and compared against  \texttt{Gemini}'s video-only analysis  (Step~2).
From video alone it captured 78\% of the points from the participant's spoken feedback, finding faults such
as audio dropouts, self-interruption, gaze drift and misidentified objects. For the remaining 22\%, Gemini's assessments contradicted participants'. For instance, P2 enjoyed the robot's story-related questions, which the VLM judged as tiresome. The VLM characterized the robot as static despite participants praising its screen animations, likely due to camera's limited visibility.

%% file: 5_discussion.tex
This initial study establishes the feasibility of continual
social harness, but visit number, participant pool size, and five rounds of learning
cannot establish sustained improvement. Five research questions arising from
our preliminary findings further characterize continual social
harness self-improvement. \textbf{RQ1: How does harness self-improvement scale?}
We will examine how increasing the number of interaction
partners and deployment days affects failure discovery,
successful modifications, and the acquisition of social
capabilities, and whether improvements generalize to new visitors. \textbf{RQ2: When do shared improvements conflict with
individual preferences?}
We will examine when improvements for some visitors introduce
regressions for others, and which social competencies benefit
from shared versus personalized harness self-improvement. \textbf{RQ3: How do human and VLM-derived feedback differ
as sources of social supervision?}
Interaction partners experience the robot's embodied behavior
in situ, potentially identifying failures overlooked by VLM
observers. We will compare their feedback, resulting harness
modifications, and effectiveness in improving social intelligence. \textbf{RQ4: Which components of Social Harness contribute
to continual improvement?}
We will evaluate ablations and variants of the learning loop
across deployment days to isolate individual component
contributions. \textbf{RQ5: Does harness self-improvement converge?}
We will examine whether improvements accumulate, plateau,
or reveal new learning opportunities, and whether plateaus
reflect diminishing learning opportunities or social intelligence challenges beyond current
foundation model and harness capabilities.

%% file: references.bib
@inproceedings{gockley2005designing,
  author    = {Gockley, Rachel and Bruce, Allison and Forlizzi, Jodi and Michalowski, Marek P. and Mundell, Anne and Rosenthal, Stephanie and Sellner, Brennan and Simmons, Reid and Snipes, Kevin and Schultz, Alan C. and Wang, Jue},
  title     = {Designing Robots for Long-Term Social Interaction},
  booktitle = {IEEE/RSJ International Conference on Intelligent Robots and Systems (IROS)},
  pages     = {1338--1343},
  year      = {2005},
  doi       = {10.1109/IROS.2005.1545303}
}

@inproceedings{park2024jibo,
  title={Jibo community social robot research platform@ scale},
  author={Park, Hae Won and Breazeal, Cynthia and Alghowinem, Sharifa and Ostrowski, Anastasia K and Ferguson, Jon and Zhang, Xiajie and Lee, Dong Won},
  booktitle={Companion of the 2024 ACM/IEEE International Conference on Human-Robot Interaction},
  pages={1346--1348},
  year={2024}
}

@InProceedings{pmlr-v235-chen24h,
  title = 	 {{MLLM}-as-a-Judge: Assessing Multimodal {LLM}-as-a-Judge with Vision-Language Benchmark},
  author =       {Chen, Dongping and Chen, Ruoxi and Zhang, Shilin and Wang, Yaochen and Liu, Yinuo and Zhou, Huichi and Zhang, Qihui and Wan, Yao and Zhou, Pan and Sun, Lichao},
  booktitle = 	 {Proceedings of the 41st International Conference on Machine Learning},
  pages = 	 {6562--6595},
  year = 	 {2024},
  editor = 	 {Salakhutdinov, Ruslan and Kolter, Zico and Heller, Katherine and Weller, Adrian and Oliver, Nuria and Scarlett, Jonathan and Berkenkamp, Felix},
  volume = 	 {235},
  series = 	 {Proceedings of Machine Learning Research},
  month = 	 {21--27 Jul},
  publisher =    {PMLR},
  url = 	 {https://proceedings.mlr.press/v235/chen24h.html}
}

@article{hong2026harnessflow,
  title={HarnessFlow: MCTS-Guided Harness Optimization for LLM Agents},
  author={Hong, Zhi and Wang, Qianlong and Wei, Hongchen and Wu, Aidan and Ying, Daohong and Kong, Mingze and Liu, Bei and Luo, Chong},
  journal={arXiv preprint arXiv:2611.06254},
  year={2026}
}

@inproceedings{wei2026evo,
  title={Evo-harness: Context-to-harness skill compilation for self-evolving agents},
  author={Wei, Tianxin and Shi, Zhan and Lin, Minhua and He, Bing and Liu, Zewen and Sang, Yisi and Bei, Yuanchen and Ning, Xuying and Zou, Jiaru and Li, Ting-Wei and others},
  booktitle={Proceedings of the 2026 Conference on Empirical Methods in Natural Language Processing},
  pages={22343--22358},
  year={2026}
}

@inproceedings{shiomi2006interactive,
  author    = {Shiomi, Masahiro and Kanda, Takayuki and Ishiguro, Hiroshi and Hagita, Norihiro},
  title     = {Interactive Humanoid Robots for a Science Museum},
  booktitle = {ACM/IEEE International Conference on Human-Robot Interaction (HRI)},
  pages     = {305--312},
  year      = {2006},
  doi       = {10.1145/1121241.1121293}
}

@inproceedings{sabanovic2006robots,
  author    = {{\v{S}}abanovi{\'c}, Selma and Michalowski, Marek P. and Simmons, Reid},
  title     = {Robots in the Wild: Observing Human-Robot Social Interaction Outside the Lab},
  booktitle = {IEEE International Workshop on Advanced Motion Control (AMC)},
  pages     = {596--601},
  year      = {2006},
  doi       = {10.1109/AMC.2006.1631758}
}

@article{leite2013social,
  author  = {Leite, Iolanda and Martinho, Carlos and Paiva, Ana},
  title   = {Social Robots for Long-Term Interaction: A Survey},
  journal = {International Journal of Social Robotics},
  volume  = {5},
  number  = {2},
  pages   = {291--308},
  year    = {2013},
  doi     = {10.1007/s12369-013-0178-y}
}

@inproceedings{liang2023code,
  author    = {Liang, Jacky and Huang, Wenlong and Xia, Fei and Xu, Peng and Hausman, Karol and Ichter, Brian and Florence, Pete and Zeng, Andy},
  title     = {Code as Policies: Language Model Programs for Embodied Control},
  booktitle = {IEEE International Conference on Robotics and Automation (ICRA)},
  pages     = {9493--9500},
  year      = {2023},
  doi       = {10.1109/ICRA48891.2023.10160591}
}

@inproceedings{ma2024eureka,
  author    = {Ma, Yecheng Jason and Liang, William and Wang, Guanzhi and Huang, De-An and Bastani, Osbert and Jayaraman, Dinesh and Zhu, Yuke and Fan, Linxi and Anandkumar, Anima},
  title     = {Eureka: Human-Level Reward Design via Coding Large Language Models},
  booktitle = {International Conference on Learning Representations (ICLR)},
  year      = {2024}
}

@article{wang2024voyager,
  author  = {Wang, Guanzhi and Xie, Yuqi and Jiang, Yunfan and Mandlekar, Ajay and Xiao, Chaowei and Zhu, Yuke and Fan, Linxi and Anandkumar, Anima},
  title   = {Voyager: An Open-Ended Embodied Agent with Large Language Models},
  journal = {Transactions on Machine Learning Research},
  year    = {2024}
}

@inproceedings{harms2004internal,
  author    = {Harms, Chad and Biocca, Frank},
  title     = {Internal Consistency and Reliability of the Networked Minds Measure of Social Presence},
  booktitle = {Seventh Annual International Workshop on Presence (PRESENCE)},
  address   = {Valencia, Spain},
  year      = {2004}
}

@inproceedings{leite2009time,
  author    = {Leite, Iolanda and Martinho, Carlos and Pereira, Andr{\'e} and Paiva, Ana},
  title     = {As Time Goes By: Long-Term Evaluation of Social Presence in Robotic Companions},
  booktitle = {IEEE International Symposium on Robot and Human Interactive Communication (RO-MAN)},
  pages     = {669--674},
  year      = {2009},
  doi       = {10.1109/ROMAN.2009.5326256}
}

@article{barchard2020measuring,
  author  = {Barchard, Kimberly A. and Lapping-Carr, Leiszle and Westfall, R. Shane and Fink-Armold, Andrea and Banisetty, Santosh Balajee and Feil-Seifer, David},
  title   = {Measuring the Perceived Social Intelligence of Robots},
  journal = {ACM Transactions on Human-Robot Interaction},
  volume  = {9},
  number  = {4},
  pages   = {1--29},
  year    = {2020},
  doi     = {10.1145/3415139}
}

@inproceedings{lin2025ccr,
  author    = {Lin, Ting-Han and Dinner, Hannah and Leung, Tsz Long and Mutlu, Bilge and Trafton, J. Gregory and Sebo, Sarah Strohkorb},
  title     = {Connection-Coordination Rapport ({CCR}) Scale: A Dual-Factor Scale to Measure Human-Robot Rapport},
  booktitle = {ACM/IEEE International Conference on Human-Robot Interaction (HRI)},
  pages     = {869--879},
  year      = {2025},
  doi       = {10.1109/HRI61500.2025.10974218}
}

@incollection{brooke1996sus,
  author    = {Brooke, John},
  title     = {{SUS}: A `Quick and Dirty' Usability Scale},
  booktitle = {Usability Evaluation in Industry},
  publisher = {Taylor \& Francis},
  pages     = {189--194},
  year      = {1996},
  doi       = {10.1201/9781498710411-35}
}

@misc{silva2024raps,
  author = {Silva, Rafael Sousa and Smith, Cailyn and Bezerra, Lara and Williams, Tom},
  title  = {Toward {RAPS}: The Robot Autonomy Perception Scale},
  note   = {arXiv preprint arXiv:2407.11236},
  year   = {2024}
}

@article{karten2026continualharness,
  title={Continual Harness: Online Adaptation for
         Self-Improving Foundation Agents},
  author={Karten, Seth and
          Zhang, Joel and
          Upaa Jr, Tersoo and
          Feng, Ruirong and
          Li, Wenzhe and
          Shi, Chengshuai and
          Jin, Chi and
          Vodrahalli, Kiran},
  journal={arXiv preprint arXiv:2605.09998},
  year={2026},
  doi={10.48550/arXiv.2605.09998}
}

@article{lee2026metaharness,
  title={Meta-Harness: End-to-End Optimization
         of Model Harnesses},
  author={Lee, Yoonho and
          Nair, Roshen and
          Zhang, Qizheng and
          Lee, Kangwook and
          Khattab, Omar and
          Finn, Chelsea},
  journal={arXiv preprint arXiv:2603.28052},
  year={2026},
  doi={10.48550/arXiv.2603.28052}
}

@inproceedings{zhang2026dgm,
  title={Darwin {G{\"o}del} Machine:
         Open-Ended Evolution of Self-Improving Agents},
  author={Zhang, Jenny and
          Hu, Shengran and
          Lu, Cong and
          Lange, Robert and
          Clune, Jeff},
  booktitle={International Conference on
             Learning Representations},
  year={2026},
  url={https://openreview.net/forum?id=pUpzQZTvGY}
}

@phdthesis{spaulding2022lifelong,
  title={Lifelong Personalization for Social Robot Learning Companions: Interactive Student Modeling Across Tasks and Over Time},
  author={Spaulding, Samuel Lee},
  school={Massachusetts Institute of Technology},
  year={2022},
  url={https://dspace.mit.edu/entities/publication/c480d76a-e590-4493-9a00-b6f5ef4c95ec}
}

@inproceedings{gordon2016affective,
  title={Affective Personalization of a Social Robot Tutor for Children's Second Language Skills},
  author={Gordon, Goren and Spaulding, Samuel and Westlund, Jacqueline Kory and Lee, Jin Joo and Plummer, Luke and Martinez, Marayna and Das, Madhurima and Breazeal, Cynthia},
  booktitle={Proceedings of the AAAI Conference on Artificial Intelligence},
  volume={30},
  number={1},
  pages={3951--3957},
  year={2016},
  doi={10.1609/aaai.v30i1.9914}
}

@article{qureshi2018intrinsically,
  title={Intrinsically Motivated Reinforcement Learning for Human-Robot Interaction in the Real-World},
  author={Qureshi, Ahmed Hussain and Nakamura, Yutaka and Yoshikawa, Yuichiro and Ishiguro, Hiroshi},
  journal={Neural Networks},
  volume={107},
  pages={23--33},
  year={2018},
  doi={10.1016/j.neunet.2018.03.014}
}

@inproceedings{zadeh2019social,
  title={{Social-IQ}: A Question Answering Benchmark for Artificial Social Intelligence},
  author={Zadeh, Amir and Chan, Michael and Liang, Paul Pu and Tong, Edmund and Morency, Louis-Philippe},
  booktitle={Proceedings of the IEEE/CVF Conference on Computer Vision and Pattern Recognition},
  pages={8807--8817},
  year={2019},
  doi={10.1109/CVPR.2019.00901}
}

@inproceedings{mathur2025social,
  title={Social Genome: Grounded Social Reasoning Abilities of Multimodal Models},
  author={Mathur, Leena and Qian, Marian and Liang, Paul Pu and Morency, Louis-Philippe},
  booktitle={Proceedings of the 2025 Conference on Empirical Methods in Natural Language Processing},
  pages={24868--24891},
  year={2025},
  publisher={Association for Computational Linguistics},
  doi={10.18653/v1/2025.emnlp-main.1264},
  url={https://aclanthology.org/2025.emnlp-main.1264/}
}

@inproceedings{kong2026siv,
  title={{SIV-Bench}: A Video Benchmark for Social Interaction Understanding and Reasoning},
  author={Kong, Fanqi and Zu, Weiqin and Chen, Xinyu and Yang, Yaodong and Zhu, Song-Chun and Feng, Xue},
  booktitle={Findings of the Association for Computational Linguistics: ACL 2026},
  pages={37379--37403},
  year={2026},
  publisher={Association for Computational Linguistics},
  doi={10.18653/v1/2026.findings-acl.1863},
  url={https://aclanthology.org/2026.findings-acl.1863/}
}

@inproceedings{wachowiak2024large,
  title={Are Large Language Models Aligned with People's Social Intuitions for Human-Robot Interactions?},
  author={Wachowiak, Lennart and Coles, Andrew and Celiktutan, Oya and Canal, Gerard},
  booktitle={IEEE/RSJ International Conference on Intelligent Robots and Systems},
  year={2024},
  doi={10.1109/IROS58592.2024.10801325}
}

@inproceedings{lee2026shrec,
  title={Social Human Robot Embodied Conversation ({SHREC}) Dataset: Benchmarking Foundational Models' Social Reasoning},
  author={Lee, Dong Won and Kim, Yubin and Jeong, Sooyeon and Guvenoz, Denison and Malachowsky, Parker and Morency, Louis-Philippe and Breazeal, Cynthia and Park, Hae Won},
  booktitle={Robotics: Science and Systems},
  year={2026},
  url={https://roboticsproceedings.org/rss22/p113.html}
}
